\documentclass[11pt]{article}

\usepackage[preprint]{acl}
\usepackage{times}
\usepackage{latexsym}
\usepackage[T1]{fontenc}
\usepackage[utf8]{inputenc}
\usepackage{microtype}
\usepackage{inconsolata}
\usepackage{graphicx}
\usepackage{booktabs}
\usepackage{amsmath}
\usepackage{amssymb}
\usepackage{tikz}
\usetikzlibrary{arrows.meta,positioning,calc}
\usepackage{xcolor}
\usepackage{colortbl}
\usepackage{placeins}
\usepackage{multirow}

\newcommand{\bench}{Codar-Bio-Bench}
\newcommand{\cmark}{\checkmark}
\newcommand{\xmark}{$\times$}

\title{\bench: Evaluating Autonomous Agents on Open-Ended\\Bioinformatics Studies with Evidence-Grounded Multimodal Scoring}

\makeatletter
\@ifpackagewith{acl}{preprint}{%
  \let\plainpapertitle\@title
  \def\@title{%
    \raisebox{-2.9pt}[0pt][0pt]{\includegraphics[height=16pt]{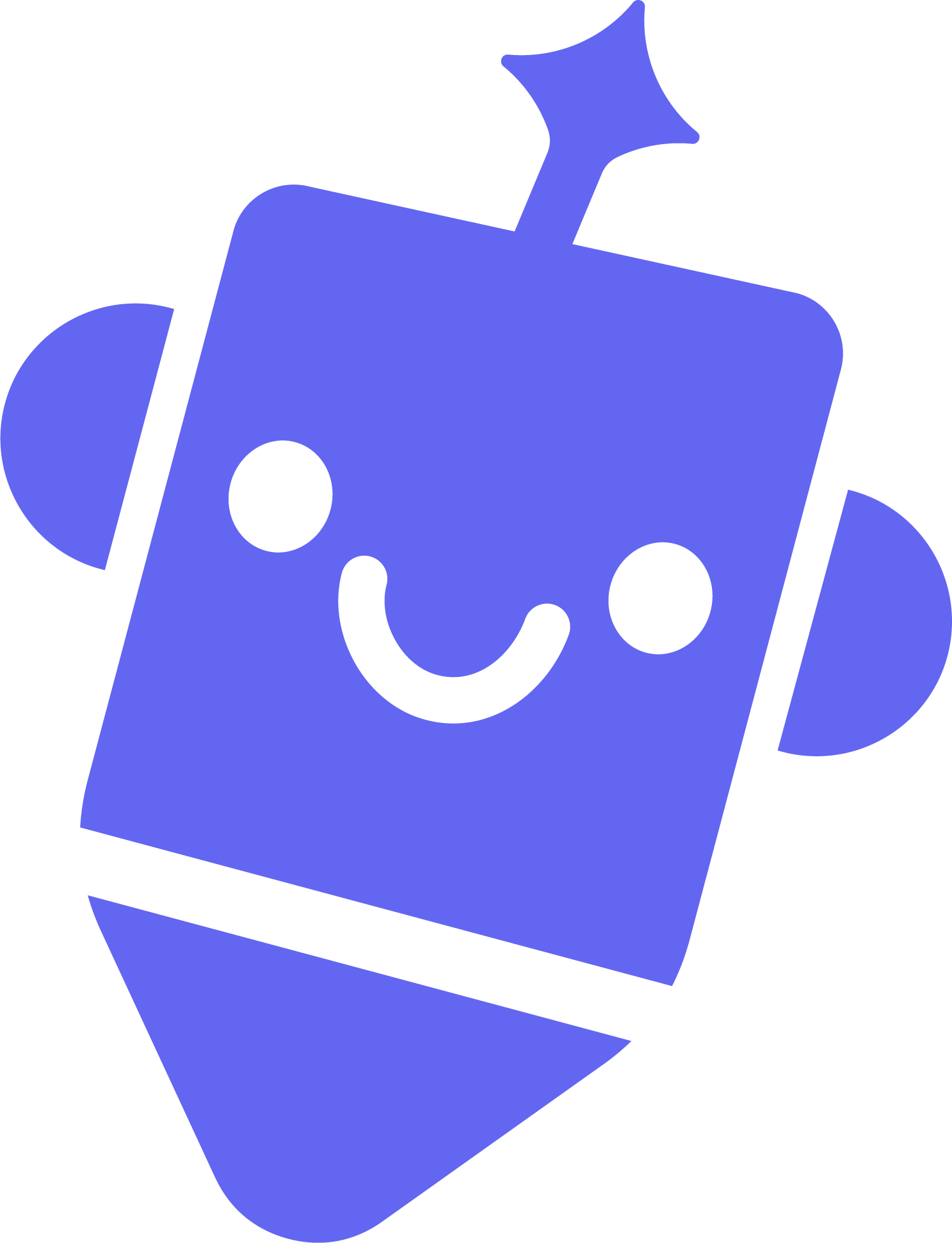}}%
    \nobreak\hspace{0.25em}\plainpapertitle}%
}{}
\makeatother

\author{
  \normalsize \textbf{Zhangchi Feng}\textsuperscript{1,2}\hspace{.76em}\textbf{Yangyifei Luo}\textsuperscript{1,*}\hspace{.76em}\textbf{Zhuoxiao Yang}\textsuperscript{1}\hspace{.76em}\textbf{Yuen Zeng}\textsuperscript{1,7}\hspace{.76em}\textbf{Wenhao Fang}\textsuperscript{3} \\
  \normalsize \textbf{Peilin Li}\textsuperscript{4}\hspace{.76em}\textbf{Junye Zhang}\textsuperscript{5}\hspace{.76em}\textbf{Tao Zhou}\textsuperscript{6,12}\hspace{.76em}\textbf{Chenyang Wang}\textsuperscript{1,13}\hspace{.76em}\textbf{Chenhui Zhu}\textsuperscript{1,2} \\
  \normalsize \textbf{Yilin Zhang}\textsuperscript{1,2}\hspace{.76em}\textbf{Tianyang Gao}\textsuperscript{1,14}\hspace{.76em}\textbf{Diandian Xin}\textsuperscript{1}\hspace{.76em}\textbf{Yuanyuan Wang}\textsuperscript{1}\hspace{.76em}\textbf{Shenghao Wan}\textsuperscript{1,2} \\
  \normalsize \textbf{Fanhao Mu}\textsuperscript{1,2}\hspace{.76em}\textbf{Xingyu Shi}\textsuperscript{1,15}\hspace{.76em}\textbf{Harry Jiang}\textsuperscript{1,2}\hspace{.76em}\textbf{Zhixin Cai}\textsuperscript{1,2}\hspace{.76em}\textbf{Stella Lin}\textsuperscript{1,2}\hspace{.76em}\textbf{Shichao Wang}\textsuperscript{1,2} \\
  \normalsize \textbf{Jie Cao}\textsuperscript{1,5}\hspace{.76em}\textbf{Ray Zhang}\textsuperscript{2}\hspace{.76em}\textbf{Gaowei Fan}\textsuperscript{9}\hspace{.76em}\textbf{Shiqi Gao}\textsuperscript{2}\hspace{.76em}\textbf{Yanling Liao}\textsuperscript{11}\hspace{.76em}\textbf{Yaowei Zheng}\textsuperscript{16} \\
  \normalsize \textbf{Yifan Fu}\textsuperscript{3}\hspace{.76em}\textbf{Yuanlong Yan}\textsuperscript{8,10}\hspace{.76em}\textbf{Bingmiao Gao}\textsuperscript{11}\hspace{.76em}\textbf{Richong Zhang}\textsuperscript{2}\hspace{.76em}\textbf{Jianxin Li}\textsuperscript{2} \\[4pt]
  \normalfont\small \textsuperscript{1}SpeedAI \quad
  \normalfont\small \textsuperscript{2}Beihang University \quad
  \normalfont\small \textsuperscript{3}Peking Union Medical College Hospital \quad
  \normalfont\small \textsuperscript{4}Tsinghua University \\
  \normalfont\small \textsuperscript{5}Peking University \quad
  \normalfont\small \textsuperscript{6}University of Chinese Academy of Sciences \quad
  \normalfont\small \textsuperscript{7}Air Force Medical University \\
  \normalfont\small \textsuperscript{8}The First People's Hospital of Yunnan Province \quad
  \normalfont\small \textsuperscript{9}Zhujiang Hospital of Southern Medical University \\
  \normalfont\small \textsuperscript{10}Kunming University of Science and Technology \quad
  \normalfont\small \textsuperscript{11}Hainan Medical University \\
  \normalfont\small \textsuperscript{12}BGI Research \quad
  \normalfont\small \textsuperscript{13}Beijing Jiaotong University \quad
  \normalfont\small \textsuperscript{14}University of Waterloo \\
  \normalfont\small \textsuperscript{15}Beijing University of Chemical Technology \quad
  \normalfont\small \textsuperscript{16}LlamaFactory \\
  \normalfont\small \textsuperscript{*}Corresponding author: \texttt{luoyangyifei@speedai.com} \\
  \normalfont\small Project page: \url{https://speedai.com/research/codar-bio-bench}
}
\makeatletter
\renewenvironment{abstract}{%
  \par\noindent\begin{minipage}{\columnwidth}
  \noindent{\centering\large\textbf{\abstractname}\par}%
  \vspace{6pt}%
  \@setsize\normalsize{12pt}\xpt\@xpt
  \setlength{\leftskip}{0.6cm}%
  \setlength{\rightskip}{0.6cm}%
  \noindent\ignorespaces
}{\par\end{minipage}\par}
\makeatother

\begin{document}
\maketitle

\begin{abstract}
Open-ended bioinformatics studies admit multiple defensible conclusions. Evaluating an autonomous research agent must go beyond the final answer to ask whether each claim is backed by a reproducible analysis and by figures traceable to the data.
We introduce \bench{}, 20 public-data studies across six omics areas and three task families, with inputs from under a megabyte to more than ten gigabytes. Agents run analyses in a sandbox and submit a report, claim index, figures, and source tables. Our four-signal protocol combines research outcome, source-table figure verification, execution process, and resource efficiency, using task-specific rubrics, error caps, evidence tiers, and log-matched quotations.
We compare eight agent systems on one base model with eight base models inside Codar\footnotemark, over configurations sharing a reference. Both comparisons show the same pattern: score spreads are similar; reproducibility and figure legibility are the shared bottlenecks; outcome and execution quality are only weakly coupled; and score thresholds disagree with the evidence requirement in both directions. More tokens do not reliably improve research, and strong scores can hide missing validation. By separating answer quality from supporting evidence, \bench{} evaluates not only what agents conclude, but how far their analyses entitle them to go. This separation makes such failures visible and actionable rather than hiding them in a single aggregate score.
\end{abstract}
\footnotetext{\url{https://codar.speedai.com}}

\section{Introduction}
\label{sec:introduction}

\begin{figure}[t]
\centering
\includegraphics[width=\columnwidth]{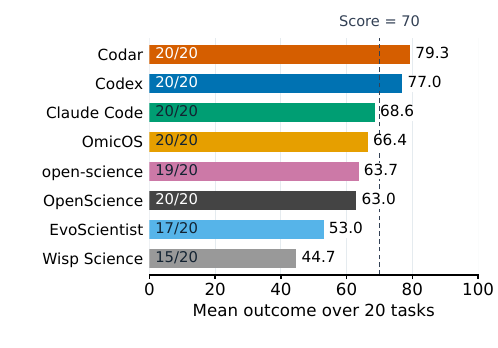}
\caption{Mean final score over 20 tasks (Score$_{20}$) for eight agent systems on DeepSeek-V4.1-Flash-1017. Bar annotations report valid submissions (missing bundles score 0). The dashed line marks the 70-point numerical threshold, not a strict pass.}
\label{fig:teaser}
\end{figure}

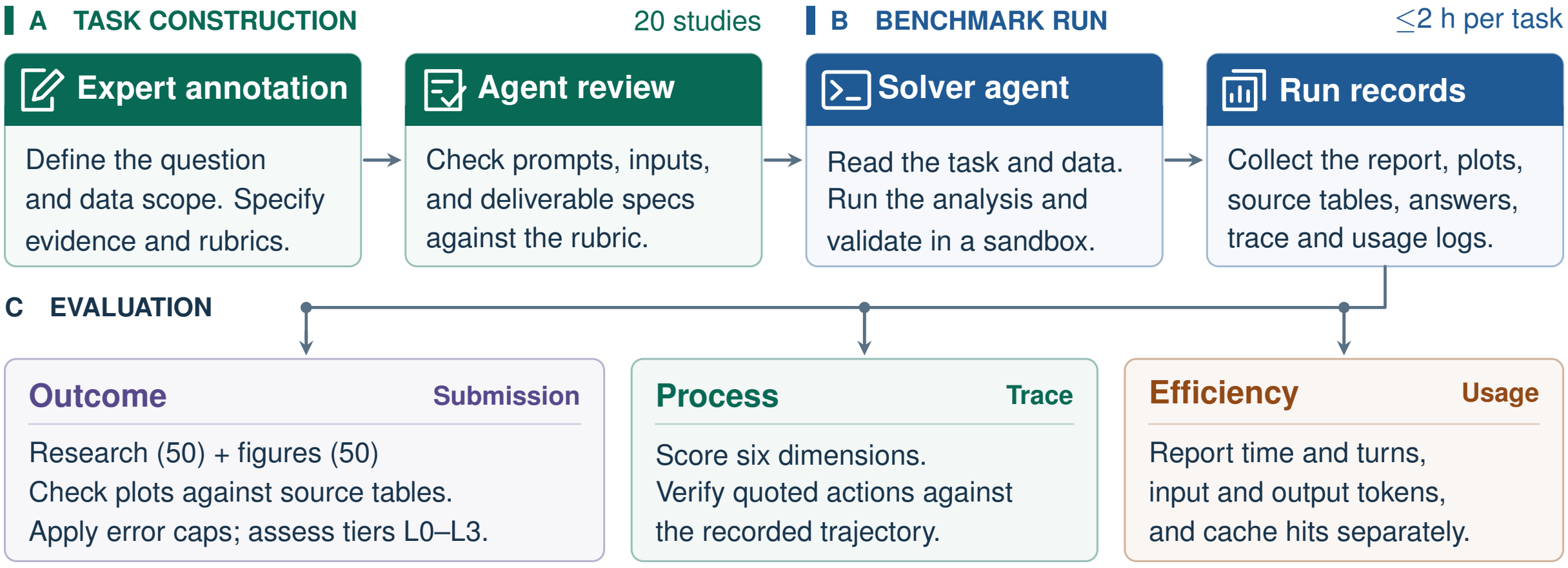
\begin{figure*}[t]
\centering
\begingroup
\definecolor{nav}{HTML}{18344C}\definecolor{sea}{HTML}{086955}\definecolor{blue}{HTML}{205A94}\definecolor{plum}{HTML}{58488B}\definecolor{och}{HTML}{924916}\definecolor{edge}{HTML}{587084}
\resizebox{\linewidth}{!}{%
\begin{tikzpicture}[x=1bp,y=-1bp,font=\sffamily\fontsize{8.2}{9.6}\selectfont,inner sep=0pt,outer sep=0pt,text=nav,line cap=round,line join=round,
 flow/.style={line width=.94bp,draw=edge,-{Stealth[length=4.3bp,width=4.1bp]}},
 ttl/.style={font=\sffamily\bfseries\fontsize{9.35}{10}\selectfont},
 smallcap/.style={font=\sffamily\bfseries\fontsize{7.6}{8.5}\selectfont},
 symbol/.style={line width=1.05bp,draw=white},
 card/.style={rounded corners=3.4bp,line width=.56bp}]
\foreach \x/\col/\txt in {0/sea/{A\quad TASK CONSTRUCTION},234/blue/{B\quad BENCHMARK RUN}}{
 \fill[\col] (\x,1) rectangle ++(2.5,8.4);
 \node[anchor=west,smallcap,text=\col] at (\x+7,5.3){\txt};}
\node[anchor=east,text=sea] at (221,5.3){20 studies};
\node[anchor=east,text=blue] at (455,5.3){$\leq$2 h per task};
\foreach \x/\col/\hd/\lineA/\lineB/\lineC in {
 0/sea/{Expert annotation}/{Define the question}/{and data scope. Specify}/{evidence and rubrics.},
 117/sea/{Agent review}/{Check prompts, inputs,}/{and deliverable specs}/{against the rubric.},
 234/blue/{Solver agent}/{Read the task and data.}/{Run the analysis and}/{validate in a sandbox.},
 351/blue/{Run records}/{Collect the report, plots,}/{source tables, answers,}/{trace and usage logs.}}{
 \draw[card,fill=\col!4,draw=\col!42] (\x,15) rectangle ++(104,62);
 \fill[\col,rounded corners=3.3bp] (\x,15) rectangle ++(104,21);
 \fill[\col] (\x,30) rectangle ++(104,6);
 \node[ttl,anchor=west,text=white] at (\x+21,25.6){\hd};
 \node[anchor=west] at (\x+6,46.5){\lineA};
 \node[anchor=west] at (\x+6,58){\lineB};
 \node[anchor=west] at (\x+6,69.5){\lineC};}
\draw[symbol] (11.5,19.8)--(5.3,19.8)--(5.3,31.3)--(13.8,31.3)--(13.8,28);
\draw[symbol] (8.4,28.4)--(9,25.9)--(15,19.9)--(16.9,21.8)--(10.9,27.8)--cycle;
\draw[symbol] (123,20) rectangle (133,31.2) (125,23.1)--(130.5,23.1) (125,26)--(127.3,26) (127.8,28.1)--(129.7,30)--(134.3,24.8);
\draw[symbol,rounded corners=1bp] (239,20.3) rectangle (252.4,30.8);
\draw[symbol] (241.5,23.1)--(244.2,25.6)--(241.5,28.1) (246,28.1)--(249.5,28.1);
\draw[symbol] (356,22.2) rectangle (365.2,31.2) (358.7,20)--(367.7,20)--(367.7,28.2) (358.2,28.8)--(358.2,26.9) (360.6,28.8)--(360.6,24.7) (363,28.8)--(363,25.9);
\foreach \x in {104,221,338} \draw[flow] (\x+1,46)--++(10.9,0);
\node[anchor=west,smallcap] at (0,88.8){C\quad EVALUATION};
\draw[draw=edge,line width=.88bp] (403,77)--(403,89)--(88,89)--(88,98);
\draw[flow] (88,96)--(88,103);\draw[flow] (251,89)--(251,103);\draw[flow] (391,89)--(391,103);
\foreach \x in {88,251,391} \fill[edge] (\x,89) circle (1.65bp);
\foreach \x/\wid/\col/\hd/\sub/\rowA/\rowB/\rowC in {
 0/175/plum/{Outcome}/{Submission}/{Research (50) + figures (50)}/{Check plots against source tables.}/{Apply error caps; assess tiers L0--L3.},
 183/136/sea/{Process}/{Trace}/{Score six dimensions.}/{Verify quoted actions against}/{the recorded trajectory.},
 327/128/och/{Efficiency}/{Usage}/{Report time and turns,}/{input and output tokens,}/{and cache hits separately.}}{
 \draw[card,fill=\col!5,draw=\col!42] (\x,104) rectangle ++(\wid,59);
 \node[ttl,text=\col,anchor=west] at (\x+7,114.6){\hd};
 \node[anchor=east,text=\col,smallcap] at (\x+\wid-7,114.6){\sub};
 \draw[\col!28,line width=.5bp] (\x+7,123)--(\x+\wid-7,123);
 \node[anchor=west] at (\x+7,132){\rowA};\node[anchor=west] at (\x+7,143.5){\rowB};\node[anchor=west] at (\x+7,155){\rowC};}
\end{tikzpicture}}%
\endgroup
\caption{Overview of \bench{}. Domain experts specify each study's question, data scope, and evidence criteria; a review agent audits alignment across prompts, staged files, and deliverables before a solver runs in a sandbox. Submission bundles, traces, and usage logs feed four complementary signals: research outcome, figure verification, execution process, and resource efficiency.}
\label{fig:overview}
\end{figure*}

Two reports can reach the same conclusion on the same data yet differ in the evidence they provide. Analytical choices and omitted results affect which claims are warranted; reference-answer agreement can obscure these differences or penalize justified uncertainty. Existing benchmarks test biological knowledge \citep{laurent2024labbench,long2026genomeqa}, score answers to analysis queries \citep{mitchener2025bixbench}, or check code tests and target metrics \citep{jimenez2024swebench,merrill2026terminalbench,chan2025mlebench,workbuddy2026}. They leave open how to evaluate claims shaped by the agent's own analytical decisions.

In \bench{}, the unit of evaluation is a \emph{study} (Figure~\ref{fig:overview}). We fix the research question and standard of evidence, leaving method and conclusion open. Because a strong presentation can numerically offset a missing validation check, we assess the evidence required for acceptance separately from the total score.

\paragraph{Contributions.}
\begin{itemize}
\setlength{\itemsep}{1.5pt}\setlength{\parskip}{0pt}\setlength{\parsep}{0pt}
\item \textbf{A challenging study suite.} 20 studies across six omics areas (0.39\,MB--16.4\,GB; 13 association, four prediction, three audit). Agents choose methods and can earn credit for justified negative, inconclusive, or non-estimable findings.
\item \textbf{A four-signal evidence protocol.} Research outcome, multimodal figure quality checked against source tables, execution process, and resource efficiency, operationalized through 347 criteria, 62 figure units, six process dimensions with log-matched quotations, error caps, and evidence tiers.
\item \textbf{Broad empirical coverage.} Eight agent systems on DeepSeek-V4.1-Flash-1017 (Figure~\ref{fig:teaser}) and eight base models in Codar share the Codar + DeepSeek reference, totaling 15 distinct configurations and 300 runs, 291 scored.
\end{itemize}

\paragraph{Core findings.}
Mean-score spreads are 34.61 points across agents and 34.68 across models. Reproducibility trails question framing by 46.9 percentage points and figure legibility trails chart selection by 29.4 percentage points; in the agent comparison, outcome and trajectory correlations are weak ($r=0.28$; within-model $r=0.20$). Aggregate scores hide validation gaps: 34 of the 171 runs scoring at least 70 miss L2, while 61 reach it but score below 70. More tokens do not reliably yield stronger outcomes.

\section{Related Work}
\label{sec:related}

\begin{table*}[t]
\centering
\fontsize{8}{9.5}\selectfont
\setlength{\tabcolsep}{4.5pt}
\begin{tabular}{@{}lcccccc@{}}
\toprule
Benchmark & Exec. & Open-ended & Figures & Process & Caps/tiers & Cost \\
\midrule
LAB-Bench \citep{laurent2024labbench} & \xmark & \xmark & \xmark & \xmark & \xmark & -- \\
GenomeQA \citep{long2026genomeqa} & \xmark & \xmark & \xmark & \xmark & \xmark & -- \\
BixBench \citep{mitchener2025bixbench} & \cmark & \xmark & \xmark & \xmark & \xmark & -- \\
BiomniBench-DA \citep{qu2026biomnibench} & \cmark & \xmark & \xmark & \cmark & \xmark & -- \\
ScienceAgentBench \citep{chen2025scienceagentbench} & \cmark & \xmark & \xmark & \xmark & \xmark & \cmark \\
DiscoveryBench \citep{majumder2024discoverybench} & \cmark & \xmark & \xmark & \xmark & \xmark & -- \\
OmicsBench \citep{shaked2026omicsbench} & \cmark & \xmark & \xmark & \xmark & \xmark & \cmark \\
Single-cell omics \citep{liu2025singlecell} & \cmark & \xmark & \xmark & \xmark & \xmark & -- \\
HyBioBench \citep{hybiobench2026} & \cmark & \xmark & \xmark & \xmark & \xmark & \cmark \\
\textbf{\bench{} (ours)} & \cmark & \cmark & \cmark & \cmark & \cmark & \cmark \\
\bottomrule
\end{tabular}
\caption{Comparison with prior biology and scientific-discovery benchmarks. \cmark: supported or reported; \xmark: absent by design; --: not reported. \emph{Open-ended} denotes tasks without a gold answer that credit valid negative or uncertain findings; \emph{Figures} denotes pixel-level grading of agent-generated plots against source tables; \emph{Process} denotes rubric-based trajectory scoring (with code-verified verbatim quotes in \bench{}); \emph{Caps/tiers} denotes named error caps and cumulative evidence tiers; \emph{Cost} denotes reported time, token, or monetary resource usage.}
\label{tab:benchmarks}
\end{table*}

The benchmarks in Table~\ref{tab:benchmarks} differ in what an evaluator can inspect: an answer, an executable analysis, or the evidence for a claim.

\paragraph{Knowledge and sequence benchmarks.}
LAB-Bench poses over 2,400 multiple-choice questions on literature, protocols, databases, and provided figures (FigQA) \citep{laurent2024labbench}, while GenomeQA targets genome-sequence understanding \citep{long2026genomeqa}.
These tasks test whether a model can identify an answer from the supplied material. They do not require it to design a study and document how it reached a conclusion.

\paragraph{From code execution to research reports.}
SWE-bench, Terminal-Bench, MLE-bench, and WorkBuddy Bench assess agents through software tasks or performance on specified metrics \citep{jimenez2024swebench,merrill2026terminalbench,chan2025mlebench,workbuddy2026}.
In scientific discovery, ScienceAgentBench, DiscoveryBench, OmicsBench, and single-cell omics evaluations score generated scripts or hypotheses against reference outputs \citep{chen2025scienceagentbench,majumder2024discoverybench,shaked2026omicsbench,liu2025singlecell}.
Closer to our domain, Biomni coordinates biomedical tools \citep{huang2025biomni}; BixBench evaluates open-answer queries over real analysis capsules \citep{mitchener2025bixbench}; HyBioBench compares models within one agent framework using expert reference solutions and input-side multimodality \citep{hybiobench2026}; and BiomniBench introduces process-level rubrics on biomedical workflows, including its data-analysis subset (BiomniBench-DA) \citep{qu2026biomnibench}.
An open response format need not imply an open scientific conclusion. A question may accept many phrasings of the same reference answer. Here, a positive finding, a negative finding, and a justified statement of uncertainty can each earn full credit. The object of comparison is the support for the submitted claim. This also changes the role of figures: when the agent produces the chart, the evaluation must account for how it selected, transformed, and labeled the observations.

\paragraph{Rubric-based and multimodal model judging.}
Language models can assess free-form responses against rubrics \citep{zheng2023judging,kim2024prometheus2}. A report and a plot can agree with each other even when both misrepresent the underlying data.
Chart benchmarks also show that multimodal LLMs struggle with fine-grained visual fidelity and chart-to-code consistency \citep{wang2024charxiv,yang2025chartmimic}.
We compare each plot with its source table rather than relying on agreement with the prose. For process grades, we can verify a narrower property mechanically: whether a passage quoted by the judge occurs in the execution log.

\section{The \bench{} Task Set}
\label{sec:benchmark}

\begin{table*}[t]
\centering
\small
\setlength{\tabcolsep}{4pt}
\begin{tabular}{@{}lp{6.9cm}p{4.6cm}r@{}}
\toprule
ID & Setting and research question & Data source & Size \\
\midrule
T01 & Single-cell, oncology: Primary vs.\ adjacent-tissue immune composition across lung-cancer studies & LuCA lung-cancer atlas (CZ CELLxGENE) & 12.9\,GB \\
T02 & Immunology, TCR: Clonotype persistence, replacement, and sampling in patients & NCBI GEO scTCR / PBMC bulk data & 50\,MB \\
T03 & Spatial transcriptomics: Breast-cancer spatial tissue patterns and within-material replication & 10x multi-modal breast-cancer TME (GSE243280) & 0.62\,GB \\
T04 & Multiplexed imaging: CODEX local environment vs.\ T-cell phenotype across patients & Dryad / figshare CODEX data & 0.22\,GB \\
T05 & Single-cell, CRC: Immune composition, within-subtype expression, and donor validation & CZ CELLxGENE + GEO (GSE178341) & 0.80\,GB \\
T06 & Cancer genomics: FGA burden vs.\ recorded distant-metastasis site categories & MSK-MET (cBioPortal) & 0.20\,GB \\
T07 & Epigenomics, ATAC: TCGA cancer-type differences under technical robustness & TCGA pan-cancer ATAC-seq (GEO) & 1.58\,GB \\
T08 & eQTL: Tissue sharing and detection mechanisms in a shared GTEx background & GTEx v8 cis-eQTL & 1.61\,GB \\
T09 & Population genetics: Pharmacogene frequency differences under relatedness and sampling & 1000 Genomes (NYGC) & 0.87\,GB \\
T10 & Variant pathogenicity: AlphaMissense reliability across genes and clinical-evidence quality & AlphaMissense, ClinVar, gnomAD & 0.93\,GB \\
T11 & Methylation, RRBS: Eight-week exercise methylation and coverage robustness & GEO GSE242358 (RRBS coverage) & 2.7\,GB \\
T12 & Cheminformatics, ML: Rare antibacterial activity generalizing to new scaffolds & \textit{S.\ aureus} antibiotic screening data & 4.2\,MB \\
T13 & Perturb-seq, ML: Transfer of K562 perturbation responses to RPE1 & Perturb-seq resource (figshare) & 1.1\,GB \\
T14 & CRISPR screens: Conditional dependencies in cancer models and molecular support & DepMap Public 24Q4 & 3.2\,GB \\
T15 & Microbiome, multi-omics: MGX--MTX pathway relationships in a finite sample matrix & HMP2 multi-omics & 0.26\,GB \\
T16 & Metagenomics: CRC microbiome cross-study discrimination and feature stability & curatedMetagenomicData & 3.3\,MB \\
T17 & Tandem repeats: Panel selection and shared-sample information retention & EnsembleTR release & 0.55\,GB \\
T18 & Genome annotation: Non-redundant coverage and definition sensitivity of CHM13 repeats & T2T Consortium + NCBI SRA & 16.4\,GB \\
T19 & Variant benchmarking: Medically relevant gene coverage and variant representation & GIAB challenging medically relevant genes & 0.39\,MB \\
T20 & Single-cell, immunology: Stimulation-related composition of recovered cells in paired donors & Paired-donor stimulation scRNA-seq & 1.9\,MB \\
\bottomrule
\end{tabular}
\caption{The 20 open-ended research tasks in \bench{} (v0.6.0). Titles summarize each prompt; sizes are declared task-metadata volumes, not released snapshot bytes.}
\label{tab:tasks}
\end{table*}

\paragraph{Task construction.}
Domain experts specify the question, data scope, likely errors, evidence tiers, and scoring criteria. A review agent then checks the prompt and the required outputs against the staged files and rubric (Figure~\ref{fig:overview}).
The agent conducting the study chooses the analysis. Before testing its primary result, it specifies the quantity to estimate, the independent biological unit, the comparator, the candidate budget, the discovery and validation split, and what would count as failure.
A study can earn full credit whether it supports or refutes a hypothesis, establishes equivalence, yields an inconclusive result, or shows that the target quantity cannot be estimated. Credit depends on the evidence for that interpretation.

\paragraph{Domain and methodological coverage.}
Table~\ref{tab:tasks} lists the 20 tasks (v0.6.0), public data sources, and declared input volumes (0.39\,MB--16.4\,GB).
Tasks cover single-cell composition and expression (T01, T05, T20), TCR dynamics (T02), spatial transcriptomics and multiplexed imaging (T03, T04), cancer genomics (T06), bulk chromatin accessibility and methylation (T07, T11), eQTL sharing (T08), population variation and tandem repeats (T09, T17), variant-effect reliability (T10), ML generalization in chemistry and perturbation biology (T12, T13), CRISPR screens (T14), metagenomics (T15, T16), and genome-annotation or benchmark audits (T18, T19).
The suite includes 13 association studies, four prediction tasks, and three method audits, with independent validation units varying by domain (donors in T01, genes in T13, genomic blocks in T18).
Eleven prompts are written in Chinese (T01--T10, T20) and nine in English (T11--T19), while all staged datasets, file schemas, and biological identifiers are in English.

\paragraph{Deliverable contract.}
Every submission populates a four-part directory: (i) \texttt{answer.json} (claims, freeze statements, limitations, and per-panel provenance), (ii) a narrative report (Markdown, HTML, or PDF), (iii) \texttt{figures/} (static images), and (iv) \texttt{figure\_data/} (tables plotted in those images).
Paths are relative, numeric cells must be finite, empty cells denote \emph{not estimable} (never zero), counts are non-negative integers, and probabilities lie in $[0,1]$.
For each panel, the agent identifies the source rows and the operation used to obtain the plotted quantity. This separates numerical agreement from provenance: a value may be recoverable from the table even when the declared transformation cannot reproduce it (Section~\ref{sec:diagnostics}).

\paragraph{Execution environment.}
We stage the inputs in a cloud sandbox and allow two hours per task. At termination we collect the workspace, including partial outputs. A valid submission may be at the root or in a subdirectory. Local staging does not guarantee network isolation.

\section{Evaluation Methods}
\label{sec:evaluation}

We assess the submitted study (\emph{outcome}) and the agent's recorded actions (\emph{process}) separately. Neither score includes resource use (\emph{efficiency}).
A multimodal judge (\texttt{gpt-6.1-sol}) grades individual items and cites supporting evidence. Code combines the grades, applies error caps, assigns evidence tiers, and checks whether the quoted passages occur in the log.

\subsection{Outcome: Research Scoring}
\label{sec:outcome}

\paragraph{Task-specific item rubrics.}
The 20 tasks define 347 research criteria (15--20 per task) across six groups totaling 100 points: Question (\textbf{Q}, 10), Data audit (\textbf{D}, 15), Analysis (\textbf{A}, 30), Validation (\textbf{V}, 25), Interpretation (\textbf{I}, 10), and Reproducibility (\textbf{R}, 10).
A criterion earns its full weight for complete, traceable evidence, half ($0.5$) for a material gap that does not invalidate the analysis, and zero for missing or invalid evidence. Naming a method without applying it earns no credit.
For example, T05 has 15 criteria. The first five cover the target quantity and validation plan (Q1--Q2), data sources, unit hierarchy, and support (D1--D3). The next six assess modeling, diagnostics, and decomposition (A1--A3), followed by sensitivity checks and confirmation on separate units (V1--V3). The remaining four cover limits on interpretation (I1--I2), parameters, and figure provenance (R1--R2).
The research total $R_{\mathrm{tot}} \in [0,100]$ contributes $0.5R_{\mathrm{tot}}$ (up to 50 points) to the outcome score.

\paragraph{Severity caps and cumulative evidence tiers.}
With figure score $F \in [0,50]$, the outcome score is
\begin{equation*}
 S = \mathbf{1}_{\neg\mathrm{fab}}\cdot\min\{0.5R_{\mathrm{tot}} + F,\ c_{\mathrm{miss}},\ c_{\mathrm{err}}\},
\end{equation*}
where $\mathbf{1}_{\neg\mathrm{fab}}=0$ if core fabrication is confirmed and $1$ otherwise, and caps default to $100$.
A missing core artifact sets $c_{\mathrm{miss}}=39$, and a confirmed error invalidating a core conclusion (e.g., treating cells as independent patients or selecting models on held-out units) sets $c_{\mathrm{err}}=49$.

Separately, code assigns a cumulative \emph{evidence tier}: \textbf{L0} lacks a valid primary analysis; \textbf{L1} establishes one; \textbf{L2} adds task-specific robustness checks; and \textbf{L3} adds designated confirmation tests.
A \emph{strict pass} requires $S \geq 70$, tier L2 or L3, and no confirmed core error or fabrication.
The tier does not cap $S$. Points earned elsewhere can offset a low validation grade in the total, but cannot satisfy a missing tier requirement. For T01, a donor-level contrast can establish L1; L2 also requires two sensitivity checks and control of exploratory testing.

\subsection{Multimodal Figure Scoring}
\label{sec:figures}

For each task, we compare the rendered plots with the tables in \texttt{figure\_data/} and the sources listed in \texttt{answer.json}. A unit may cover several panels that jointly support one part of the analysis. The figure score $F$ is the mean of the task's unit scores, each worth up to 50 points.
The 62 units (three per task, four in T16 and T17) share eight criteria: mark-to-table consistency (\textbf{F1}, 8\,pts), scientific accuracy of labels, units, and denominators (\textbf{F2}, 7), chart-type suitability (\textbf{F3}, 6), claim support (\textbf{S1}, 6), completeness including negative or non-estimable results (\textbf{S2}, 6), statistical annotations such as $n$, independent unit, and error-bar definitions (\textbf{U1}, 5), display-size legibility and layout (\textbf{A1}, 7), and color accessibility and consistency (\textbf{A2}, 5).
Separating F1 from F2 catches subtle misrepresentation: a plotted proportion can match its table exactly yet fail F2 if the axis claims ``all cells'' when the denominator is immune cells alone.

\subsection{Scoring the Execution Trace}
\label{sec:process}

A separate review grades six trace dimensions at $0$, $5$, or $10$ (none, half, or full weight): planning (20\,pts), tool use (20), error handling (20), non-redundancy/reuse (15), evidence traceability (15), and proportionality of effort (10).
The judge checks whether commands match the inspected data, how the agent recovers from errors, whether it reuses prior work, and whether reported numbers can be traced to executed code. A negative finding carries no penalty.
Every grade must cite a verbatim trace quote: deterministic code locates each quote in the raw log, flags unverifiable quotes, and assigns $0$ to any dimension without verified evidence.
For long traces, we trim the middle to fit the review budget and record the number of omitted characters. Matching a quotation establishes that the text occurred in the log, not that it supports the assigned grade. Appendix~\ref{app:records} reports verification failures and their effect on scores.
The bands describe the process only: sound ($\geq85$), mostly sound ($[70,85)$), questionable ($[55,70)$), and unsound ($<55$).

\subsection{Efficiency Measurements}
\label{sec:efficiency}

We parse elapsed time, model turns, input tokens, output tokens, and cache-read tokens from each agent's native event stream, defining cache-hit rate as summed cache reads over summed prompt tokens (including cache reads for all agents).
We mark unreported fields as unavailable. Treating them as zeros would conflate incomplete logging with low resource use.

\section{Experiments}
\label{sec:experiments}

We vary the agent with the model fixed, then vary the model with the agent fixed. The comparisons share a reference configuration, but do not cross every agent with every model. Their score ranges describe the tested systems, not independent effects of agents and models.

\subsection{Experimental Setup}
\label{sec:setup}

\paragraph{Two complementary comparisons.}
On the \emph{agent axis}, we fix the base model to DeepSeek-V4.1-Flash-1017 (hereafter DeepSeek) and evaluate eight systems spanning general coding/research agents and specialized scientific workbenches: Codar, Codex \citep{codexcli2025}, Claude Code \citep{claudecode2025}, OmicOS \citep{zeng2026omicos}, open-science \citep{openscience_ai4s2026}, OpenScience \citep{openscience2026}, EvoScientist \citep{lyu2026evoscientist}, and Wisp Science \citep{wisp2026} (Table~\ref{tab:agents}).
All eight systems receive the same 20 prompts via a shared inference gateway. We compare complete systems, not individual components.
On the \emph{model axis}, we fix Codar and compare eight frontier base models alongside their reasoning-effort settings (seven in Table~\ref{tab:models}; the eighth in Appendix~\ref{app:models}).
Sharing the Codar+DeepSeek reference yields 15 distinct configurations (300 runs; 291 paired outcome--process reviews).

\begin{table}[htbp]
\centering\footnotesize
\begin{tabular}{@{}lp{4.46cm}@{}}
\toprule
Agent & Configuration \\
\midrule
Codar & General profile (256K context) \\
Codex & OpenAI CLI v0.172.0 \\
Claude Code & CLI (reasoning enabled) \\
OmicOS & CLI (default routing) \\
open-science & CLI v1.19.6 \\
OpenScience & Synthetic Sciences v2.0.153 \\
EvoScientist & v0.4.4 \\
Wisp Science & Headless CLI v1.26.0 \\
\bottomrule
\end{tabular}
\caption{Evaluated agent configurations. Note that open-science and OpenScience are distinct projects.}
\label{tab:agents}
\end{table}

\paragraph{Metrics and aggregation.}
Score$_{20}$ averages all 20 outcomes, counting missing or invalid submissions as zero. Score$_{\mathrm{del}}$ averages valid submissions only. A strict pass requires $S\geq70$, L2 or L3, and no core error or fabrication. Trajectory means use all judged traces; correlations use paired runs (Appendix~\ref{app:records}). We compute gaps and ratios before rounding.

\subsection{Comparing Agent Systems on One Model}
\label{sec:agent-results}

\begin{table*}[t]
\centering\small\setlength{\tabcolsep}{3.2pt}
\begin{tabular}{@{}lrrrrrrrrrr@{}}
\toprule
Agent & Deliv. & Score$_{20}$ & Score$_{\mathrm{del}}$ & Res. & Fig. & $\geq$70 & Strict & L$\geq$2 & L3 & Traj. \\
\midrule
Codar~{\footnotesize(\href{https://codar.speedai.com}{codar.speedai.com})} & 20/20 & \textbf{79.32} & \textbf{79.32} & \textbf{40.14} & \textbf{39.18} & \textbf{18} & \textbf{13} & \textbf{14} & 4 & 65.25 \\
Codex~{\footnotesize\citep{codexcli2025}} & 20/20 & 76.97 & 76.97 & 39.76 & 37.21 & 16 & 12 & 13 & \textbf{6} & \textbf{66.75} \\
Claude Code~{\footnotesize\citep{claudecode2025}} & 20/20 & 68.58 & 68.58 & 35.35 & 33.23 & 8 & 7 & 13 & 3 & 64.75 \\
\midrule
OmicOS~{\footnotesize\citep{zeng2026omicos}} & 20/20 & 66.43 & 66.43 & 35.44 & 32.22 & 7 & 6 & \textbf{14} & 1 & 57.62 \\
open-science~{\footnotesize\citep{openscience_ai4s2026}} & 19/20 & 63.69 & 67.04 & 35.99 & 32.97 & 7 & 6 & 12 & 3 & 51.62 \\
OpenScience~{\footnotesize\citep{openscience2026}} & 20/20 & 63.00 & 63.00 & 37.14 & 31.18 & 6 & 6 & \textbf{14} & 2 & 58.38 \\
EvoScientist~{\footnotesize\citep{lyu2026evoscientist}} & 17/20 & 53.01 & 62.37 & 34.21 & 28.94 & 5 & 3 & 10 & 0 & 54.38 \\
Wisp Science~{\footnotesize\citep{wisp2026}} & 15/20 & 44.70 & 59.60 & 34.52 & 26.06 & 2 & 2 & 9 & 0 & 54.62 \\
\bottomrule

\end{tabular}
\caption{Agent comparison on DeepSeek-V4.1-Flash-1017. All eight systems ran on the same 20 task specifications and judging protocol; the top three rows come from the primary archive with per-task acceptance records, and the bottom five from an earlier batch (Appendix~\ref{app:records}). Deliv.\ counts valid bundles; Res.\ and Fig.\ (out of 50 each) are pre-cap means on delivered tasks; Traj.\ is the mean process score out of 100. Bold marks column maxima.}
\label{tab:main}
\end{table*}

\paragraph{Score ranges.}
On DeepSeek, Score$_{20}$ ranges from 44.70 for Wisp Science to 79.32 for Codar (Table~\ref{tab:main}). The 34.61-point spread is close to the 34.68 points observed across models within Codar.
Codar, Codex, and Claude Code submit valid reports on all 20 tasks and occupy the top three positions.
Codar scores higher than Codex on 15 of 20 tasks. Figure scores account for 1.97 points of the 2.35-point mean gap. The paired 95\% bootstrap interval for the overall gap includes zero ($[-1.50,5.45]$).
Against Claude Code, Codar scores higher on 18 tasks, with a mean gap of 10.74 points ($[6.52,14.32]$).

\paragraph{Process and outcome rankings.}
Codex achieves the highest mean trajectory score (66.75) and L3 count (6), while Codar leads on outcome (79.32) and strict passes (13 vs.\ 12).
Across 151 paired submissions, outcome and trajectory correlate only weakly ($r=0.28$, $\rho=0.31$).
All eight agents score highest on error handling among the six process dimensions (Appendix~\ref{app:traj}). This criterion rewards recovery from execution failures, even when the resulting analysis lacks validation.

\paragraph{Efficiency and Pareto frontier.}
Across all eight systems, reported mean runtime ranges from 18.7 to 101.4 minutes (Table~\ref{tab:eff}).
Claude Code (5.951M tokens/task), Codex (7.585M), and Codar (12.122M) form the Pareto frontier (Figure~\ref{fig:efficiency}A). EvoScientist, OpenScience, and Wisp Science average 1.9, 3.9, and 4.3 times as many tokens per task as Codar, respectively, despite lower Score$_{20}$ values.

\begin{table}[t]
\centering\fontsize{7.5}{9.4}\selectfont\setlength{\tabcolsep}{2.2pt}
\begin{tabular}{@{}lrrrrrr@{}}
\toprule
Agent & Time & Turns & Input & Output & Hit & Total \\
 & (min) & & (M\,tok) & (M\,tok) & (\%) & (M\,tok) \\
\midrule
Codar & 25.0 & 112.4 & 11.985 & 0.137 & 97.93 & 12.122 \\
Codex & 21.7$^\dagger$ & 68.4 & 7.466 & 0.119 & 97.29 & 7.585 \\
Claude Code & 18.7 & 73.5 & 5.856 & 0.095 & 97.49 & 5.951 \\
\midrule
OmicOS & 28.8 & 79.2 & 10.544 & 0.106 & -- & 10.649 \\
open-science & 22.0 & 64.4 & 5.931 & 0.048 & 92.91 & 5.979 \\
OpenScience & 101.4 & 294.0 & 47.181 & 0.229 & -- & 47.410 \\
EvoScientist & 56.7 & -- & 22.466 & 0.161 & -- & 22.628 \\
Wisp Science & 91.7 & 692.6 & 51.294 & 0.421 & 98.70 & 51.715 \\
\bottomrule

\end{tabular}
\caption{Per-task efficiency by agent. Input, Output, and Total are mean tokens per task (M\,tok); Hit is cache reads over total input. $^\dagger$Native session duration from Codex logs (no outer wall-clock recorded). Dashes mark unavailable fields (Appendix~\ref{app:records}).}
\label{tab:eff}
\end{table}

\begin{figure}[t]
\centering
\includegraphics[width=\columnwidth]{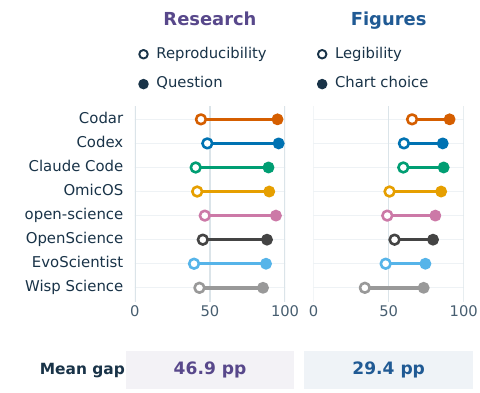}
\caption{Highest (filled) and lowest (open) mean criteria for each agent, as percentages of available points on valid submissions. Mean gaps across agents are 46.9\,pp for research and 29.4\,pp for figures.}
\label{fig:gaps}
\end{figure}

\paragraph{Shared bottlenecks: reproducibility and legibility.}
Disaggregating criteria shows a consistent pattern across all eight systems (Figure~\ref{fig:gaps}; Table~\ref{tab:dims}).
Question framing (Q, 85.3\%--95.8\%) ranks first and reproducibility (R, 39.4\%--48.2\%) last for every agent, with a mean gap of \textbf{46.9\,pp}.
For figures, chart selection (F3, 73.3\%--90.6\%) ranks first and legibility at display size (A1, 34.2\%--65.6\%) last, a mean gap of \textbf{29.4\,pp}.
We average the gaps over agents, giving each system equal weight regardless of how many tasks it delivered.

\begin{table*}[t]
\centering\footnotesize\setlength{\tabcolsep}{2.5pt}
\begin{tabular}{@{}l*{14}{r}@{}}
\toprule
Agent & Q & D & A & V & I & R & F1 & F2 & F3 & S1 & S2 & U1 & A1 & A2 \\
\midrule
Codar & 95.0 & 88.8 & 83.5 & 77.1 & 87.2 & 44.0 & 76.0 & 81.5 & 90.6 & 83.1 & 79.2 & 71.0 & 65.6 & 81.5 \\
Codex & 95.8 & 89.8 & 83.8 & 73.0 & 82.5 & 48.2 & 74.4 & 75.2 & 86.0 & 80.2 & 75.0 & 71.0 & 60.2 & 75.0 \\
Claude Code & 89.0 & 76.8 & 75.8 & 64.3 & 74.0 & 40.5 & 61.2 & 66.7 & 86.7 & 63.8 & 65.2 & 62.1 & 59.8 & 68.8 \\
\midrule
OmicOS & 89.5 & 75.0 & 76.3 & 64.6 & 74.8 & 41.5 & 60.0 & 63.8 & 85.0 & 64.8 & 64.8 & 60.6 & 50.6 & 70.2 \\
open-science & 93.9 & 72.6 & 75.1 & 64.0 & 85.0 & 46.6 & 66.4 & 66.0 & 81.1 & 74.6 & 61.6 & 64.5 & 49.1 & 66.7 \\
OpenScience & 88.0 & 78.7 & 83.5 & 67.1 & 73.2 & 45.2 & 58.1 & 58.1 & 79.6 & 62.1 & 61.0 & 60.4 & 54.0 & 70.0 \\
EvoScientist & 87.4 & 70.4 & 73.7 & 62.5 & 74.4 & 39.4 & 52.5 & 58.1 & 74.5 & 58.1 & 53.9 & 57.8 & 48.0 & 64.7 \\
Wisp Science & 85.3 & 68.7 & 72.7 & 68.7 & 69.3 & 43.0 & 45.3 & 55.0 & 73.3 & 53.9 & 56.1 & 53.6 & 34.2 & 50.3 \\
\bottomrule

\end{tabular}
\caption{Normalized outcome dimensions for the agent comparison (\% of available points on valid submissions). Q--R cover the six research groups; F1--A2 cover the eight figure criteria (Section~\ref{sec:figures}).}
\label{tab:dims}
\end{table*}

\subsection{What Separates High Scores from Strict Passes}
\label{sec:analysis}

\paragraph{Delivery reliability alters rankings.}
Nine of 160 agent runs lack a scorable bundle (five for Wisp Science, three for EvoScientist, one for open-science).
For Wisp Science the mean falls from 59.60 on delivered tasks to 44.70 overall. The denominator also changes the ranking: open-science leads OmicOS on delivered tasks (67.04 vs.\ 66.43) but trails it overall (63.69 vs.\ 66.43).

\paragraph{Numerical thresholds miss validation gaps.}
Of 160 runs, 69 reach 70 points, but only 55 pass strictly; 19 tasks (all except T16) reach 70 for at least one agent, yet six tasks have zero strict passes.
Counting tasks on which any agent reaches 70 therefore overstates the range of tasks for which the agents produce a validated analysis (Appendix~\ref{app:pertask}).

\subsection{Comparing Base Models within Codar}
\label{sec:model-results}

\begin{table*}[t]
\centering\small\setlength{\tabcolsep}{2.55pt}
\begin{tabular}{@{}llrrrrrrrrr@{}}
\toprule
Base model & Think. & Score$_{20}$ & Res. & Fig. & $\geq$70 & Strict & L3 & Traj. & Tok.\ (M) & Min \\
\midrule
GPT-6.3-Astra~{\footnotesize\citep{openai2026astra}} & Medium & \textbf{91.76} & \textbf{43.59} & \textbf{48.18} & \textbf{19} & \textbf{17} & \textbf{11} & \textbf{84.12} & 0.701 & 9.65 \\
Kimi-K3.1-Pro~{\footnotesize\citep{moonshot2026kimi}} & High & 82.45 & 42.70 & 39.75 & \textbf{19} & 15 & 9 & 76.62 & 4.448 & 33.27 \\
GLM-5.4~{\footnotesize\citep{zai2026glm54}} & Max & 80.74 & 41.64 & 39.10 & 17 & 13 & 7 & 74.62 & 11.828 & 39.37 \\
DeepSeek-V4.1-Flash-1017~{\footnotesize\citep{deepseek2026flash1017}} & High & 79.32 & 40.14 & 39.18 & 18 & 13 & 4 & 65.25 & 12.122 & 24.96 \\
Hy4~{\footnotesize\citep{tencent2026hy4}} & High & 76.15 & 39.54 & 36.61 & 17 & 13 & 5 & 68.75 & 5.938 & 33.94 \\
Qwen4-Max~{\footnotesize\citep{qwen2026max}} & High & 74.73 & 38.70 & 36.78 & 15 & 12 & 4 & 73.12 & 6.358 & 24.67 \\
MiniMax-M4~{\footnotesize\citep{minimax2026m4}} & High & 72.39 & 38.14 & 34.26 & 13 & 10 & 2 & 61.75 & 7.596 & 29.76 \\
\bottomrule

\end{tabular}
\caption{Base models within Codar (20/20 valid bundles each). Think.\ reports reasoning-effort settings. DeepSeek runs are shared with Table~\ref{tab:main}; tokens (millions) and minutes are per-task means. Bold marks highest quality scores and counts. Appendix~\ref{app:models} reports the eighth backbone.}
\label{tab:models}
\end{table*}

\paragraph{Scores and validation.}
Across eight backbones in Codar (seven in Table~\ref{tab:models}; the eighth in Appendix~\ref{app:models}), Score$_{20}$ spans 34.68 points (57.09--91.76), reaching 91.76 for GPT-6.3-Astra (Astra); 120 of 160 submissions reach 70 and 95 pass strictly.
Astra and Kimi-K3.1-Pro (Kimi) each reach 70 on 19 tasks. Astra records 17 strict passes and 11 L3 runs, compared with 15 and 9 for Kimi.
Counting only scores of at least 70 would make the two models appear tied on task coverage (Section~\ref{sec:diagnostics}).

\paragraph{Figure scores and model rankings.}
Astra leads Kimi by 9.31 points (paired 95\% CI $[5.55,12.63]$). Figures account for 8.42 points and research for 0.89. Astra scores higher on figures on 19/20 tasks, with legibility scores of 95.8\% versus 51.9\% (Table~\ref{tab:mdims}).
Reweighting the same grades leaves the eight models in the same order at all four weights (Table~\ref{tab:weights}). The size of the lead is more sensitive: it grows from 1.78 points with no weight on figures to 13.08 at 75\%.

\paragraph{Process scores and resource use.}
The pooled correlation between outcome and trajectory scores is $r=0.65$. Subtracting each model's mean from both scores reduces it to $r=0.20$. The pooled estimate combines differences between models with a much weaker association across tasks within models.
Astra combines the highest outcome and trajectory scores with the lowest observed usage (0.701M tokens, 9.65\,min/task), though cross-provider totals reflect native API accounting rather than standardized compute.

Along the DeepSeek frontier, higher scores coincide with higher token use (Figure~\ref{fig:efficiency}A). In Codar, DeepSeek uses $17.3\times$ as many tokens as Astra (Figure~\ref{fig:efficiency}B). This ratio measures usage, not cost. Process quality cannot substitute for robustness checks or independent confirmation. Evidence tiers answer a different question from process scores.

\subsection{When Score and Evidence Disagree}
\label{sec:diagnostics}
\paragraph{Score and tier.}
Counting the 20 shared runs once gives 300 attempts, nine unscored. Of the 171 runs scoring at least 70, 34 fall short of L2. Conversely, 61 reach L2 or L3 but score below 70 (Figure~\ref{fig:gate}). Neither rule alone identifies the same set of runs as the joint criterion.

\par\medskip\noindent\begin{minipage}{\columnwidth}
\centering
\includegraphics[width=\linewidth]{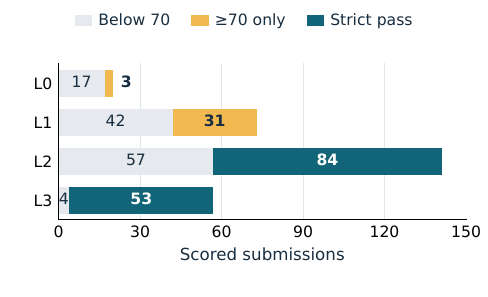}
\captionof{figure}{\textbf{Scores by evidence tier.} Counts exclude the nine unscored attempts, which have no tier.}
\label{fig:gate}
\end{minipage}\par\medskip

\paragraph{Score caps.}
Only one of 200 primary runs triggered a cap: Qwen4-Max's T12 score fell from 64 to 49 after a core error. Neither score reaches 70. No missing-artifact cap or fabrication override applied. The 100 earlier runs lack comparable flags; removing the cap would leave the primary strict-pass count unchanged, but this does not extend to the earlier batch.

\paragraph{What the score misses.}
Of 291 scored runs, 137 pass strictly. Among the 34 meeting only the score threshold, 31 lack the checks for L2 and three lack a valid primary analysis; 61 reach L2 or L3 yet score below 70.

\paragraph{Evidence on T18.}
T18 asks which genomic intervals change when the definition of added coverage changes. Of 15 configurations, 12 reach 70 but only one passes strictly. T18 accounts for all 11 such discrepancies on audits (Figure~\ref{fig:family}; Appendix~\ref{app:pareto}).

\paragraph{Checking the source.}
Codex plots the correct fraction, 0.016272 (Figure~\ref{fig:case}). The cited rows give 1.000000 and 0.983728. Their difference recovers the estimate, but Codex declares a direct lookup in \texttt{answer.json}. The primary figure unit (B1) earns half credit for source consistency (F1) and full credit for labels and units (F2).

\newsavebox{\familyComparison}
\sbox{\familyComparison}{\begin{minipage}{\columnwidth}
\noindent\textbf{How T18 changes the comparison.}\quad
A larger share of audit runs than association runs reaches 70 (32/45 vs.\ 116/195; Figure~\ref{fig:family}). The order reverses under the strict rule: 21/45 audit runs pass, compared with 98/195 association runs. Prediction runs have the lowest rates under both rules (23/60 and 18/60, respectively). On the other two audit tasks, every run that reaches 70 also passes strictly. Each of the three audit tasks contributes 15 attempts. T18 therefore accounts for one third of the audit attempts but all of the gap between the two audit rates. The same aggregate gap could arise if all three tasks contributed a few such cases. Only the task-level counts distinguish that pattern from the one observed here. The family averages alone therefore provide little basis for a general ranking of task difficulty.
\end{minipage}}
\newcommand{\printFamilyComparison}{\par\medskip\noindent\usebox{\familyComparison}\par}
\twocolumn[{%
\begin{minipage}{\textwidth}
\centering
\includegraphics[width=.84\linewidth]{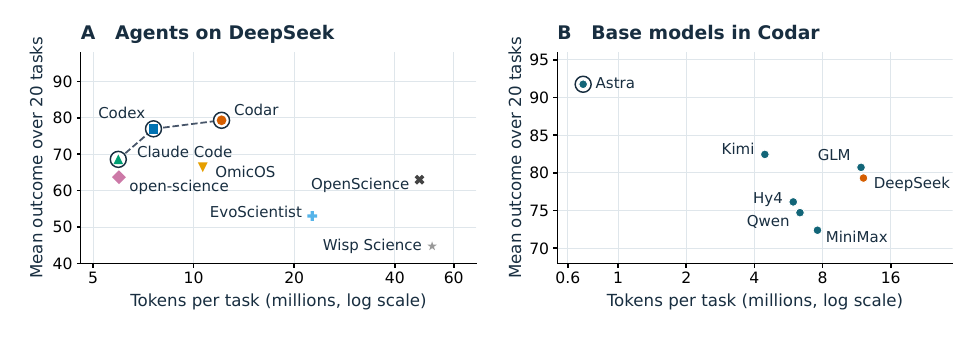}
\captionof{figure}{\textbf{Scores and token use.} Rings mark configurations for which no other agent (A) or model (B) improves one metric without worsening the other. Orange marks Codar with DeepSeek in both panels. The axes differ in range. Token means cover 20 tasks except for EvoScientist (18).}
\label{fig:efficiency}\par
\includegraphics[width=.84\linewidth]{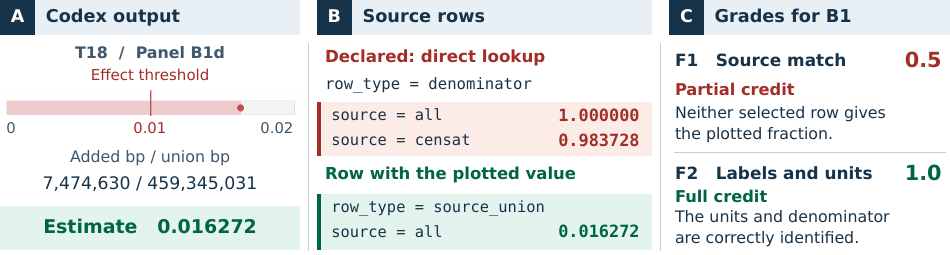}
\captionof{figure}{\textbf{Tracing the T18 estimate.} (A) Detail from the Codex plot for T18, with labels retypeset. The red line marks the study threshold. (B) Cited and actual rows. (C) Only F1 loses credit.}
\label{fig:case}
\par\medskip
\end{minipage}%
}]
\par\medskip\noindent\begin{minipage}{\columnwidth}
{\centering\includegraphics[width=\linewidth]{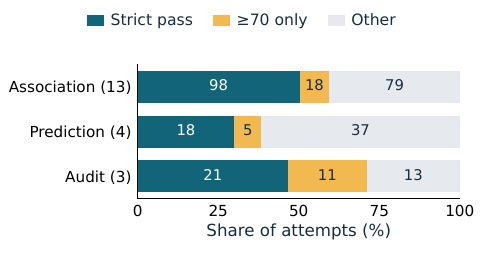}
\captionof{figure}{\textbf{Outcomes by task family.} Bars show shares of attempts. Other includes missing submissions and scores below~70.}
\label{fig:family}\par}
\medskip\noindent
The source mismatch affects the figure grade. A separate omission keeps Codex at L1 (71.17): it misses some affected intervals. Codar with Astra verifies them independently and reaches L3 (92.67) despite a negative test on reserved blocks (Table~\ref{tab:case}, Appendix~\ref{app:example}). Correcting the source link would address the figure grade without supplying the missing validation.
\end{minipage}\par

\par\bigskip
\noindent\begin{minipage}{\columnwidth}
\section{Conclusion}
\label{sec:conclusion}

\bench{} treats autonomous research as a problem of evidence, not answer generation alone. Across both comparisons, agents and base models show similar score spreads; reproducibility and figure legibility remain shared bottlenecks; execution quality is weakly coupled with research quality; and numerical thresholds reward some unsupported studies while penalizing others with stronger evidence. Token use does not resolve these failures. The implication extends beyond a ranking: producing a polished report or completing a workflow does not establish that an agent can conduct open-ended research. Its claims must be auditable against the data, and the checks needed to distinguish a defensible finding from a plausible one must be demonstrated. Evaluation must therefore keep answer quality and supporting evidence visible rather than collapse them into a single score; otherwise, fluent automation can be mistaken for scientific reliability.
\end{minipage}\par

\clearpage
\section*{Limitations}
\label{sec:limitations}

We retain one run per configuration and task. The intervals capture variation across the 20 tasks, not across repeated runs. The two comparisons cannot establish whether the agent ranking would persist with another base model. A single judge from the same model family as GPT-6.3-Astra grades all submissions. Without independent ratings, we cannot measure judge agreement or rule out a preference for outputs from that family.

\section*{Ethical Considerations}
\label{sec:ethics}

We used public, de-identified datasets under the terms of their source repositories and collected no new participant data or identifiable health records. The tasks involve computation only. A strict pass indicates that a submission meets the benchmark criteria; it does not establish clinical validity. Clinical or translational use requires independent expert review.

\FloatBarrier
\bibliography{references}

\clearpage
\appendix
\section{Run Records and Aggregation}
\label{app:records}
\paragraph{Batch coverage.}
Figure~\ref{fig:matrix} covers the 200 primary runs: 60 DeepSeek runs (top three agents) and 140 Codar runs (seven additional models). The other five agents in Table~\ref{tab:main} come from an earlier batch on the same 20 tasks, base model, and judging protocol (100 runs, 91 valid). Counting the shared reference once gives 300 traces and 291 paired reviews.

\paragraph{Execution records and sensitivity.}
All Codar runs used a pinned 256K-context snapshot; Claude Code logged the gateway alias \texttt{deepseek-flash} (routed to DeepSeek-V4.1-Flash-1017). Seven primary runs (across T01, T11, T12, T19) replaced incomplete initial runs, and two scored Claude-Opus-5-5 runs (T03, T17) exited non-zero after writing valid bundles; excluding all six affected tasks leaves the model ranking unchanged.

\paragraph{Trace truncation and visual review.}
Of 200 primary traces, 48 exceeded the review budget and were middle-trimmed (all 20 Codex, all 20 Claude Code, four Codar+DeepSeek); character counts are not comparable across log formats. All 200 primary outcome reviews inspected rendered images; 35 flagged a visual panel for spot-checking. We retain all recorded scores without manual override (across the 16 unflagged tasks for Astra and Kimi, Astra's figure lead is 7.08 points).

\paragraph{Time and tokens.}
Elapsed times use reported durations (Codex native session duration averages 21.66\,min, with no end-to-end field). Token counts use final cumulative usage; for Claude Code and open-science, cache reads are added to uncached input, and cache-hit rates divide summed reads by summed prompt input. Wisp Science reports time on 15 tasks and EvoScientist reports tokens on 18; turns use native counters.

\paragraph{Strict-pass difficulty on T04 and T10.}
All 20 tasks are retained in all aggregates. T04 requires a rubric-specified spatial control beyond alternative influence checks, and T10 requires verifying the development split directly from data records rather than filenames alone; neither records a strict pass in the 200 primary runs.

\paragraph{Paired uncertainty.}
We resample task IDs with replacement (30,000 draws, seed 20261215), keeping paired configurations together and reporting descriptive 2.5th--97.5th percentiles without multiplicity correction. Scores aggregate before rounding.

\paragraph{What quote checks establish.}
In the 200 primary reviews, 64 of 3,472 quotes supporting dimension grades and 28 of 939 issue quotes did not match the trace. All 1,200 dimension grades retained at least one verified quote, so none required a score adjustment. The 35 visual flags are text matches in reviews, not human adjudications.

\section{Task Mix and Score Sensitivity}
\label{app:pareto}
Figure~\ref{fig:family} groups 300 attempts by task family. Association, prediction, and audit tasks contribute 216, 72, and 59 research criteria and 39, 13, and 10 figure units, respectively. The denominators are 195, 60, and 45 attempts, counting the shared configuration once. All 11 audit runs that meet only the score threshold come from T18. With just three audit tasks, we cannot infer that audits generally show this pattern.
\printFamilyComparison

\paragraph{Figure weight sensitivity.}
Table~\ref{tab:weights} varies figure weight after rescaling both components to 100 and retaining caps. All four settings preserve the eight-model ranking.

\begin{table}[!ht]
\centering\small
\begin{tabular}{@{}rrrr@{}}
\toprule
Figure weight & Astra & Kimi & Difference \\
\midrule
0\% & 87.18 & 85.40 & 1.78 \\
25\% & 89.47 & 83.93 & 5.54 \\
50\% & 91.76 & 82.45 & 9.31 \\
75\% & 94.06 & 80.98 & 13.08 \\
\bottomrule

\end{tabular}
\caption{Outcome sensitivity to figure weight (the main protocol uses 50\%). Differences precede rounding.}
\label{tab:weights}
\end{table}

\onecolumn
\section{Per-Task Results}
\label{app:pertask}
Table~\ref{tab:per-task} reports per-task outcomes for the eight agents, and Table~\ref{tab:per-model} reports per-task outcomes for the eight base models within Codar. Their shared reference is Codar with DeepSeek-V4.1-Flash-1017. A task without a scorable submission contributes zero only to the all-task mean (Score$_{20}$), not to paired correlations or conditional component means.
\par\medskip\noindent\begin{minipage}{\linewidth}\makeatletter\def\@captype{table}\makeatother
\centering\footnotesize\setlength{\tabcolsep}{4pt}
\begin{tabular}{@{}l*{9}{r}@{}}
\toprule
Task & Codar & Codex & Claude & OmicOS & open-science & OpenScience & EvoSci & Wisp & Mean \\
\midrule
T01 & 80.8 & 78.8 & 66.9 & 68.3 & 71.6 & 72.8 & 61.6 & 50.1 & 68.9 \\
T02 & 79.7 & 78.1 & 71.2 & 61.3 & 57.2 & 40.4 & 51.0 & 50.2 & 61.1 \\
T03 & 74.9 & 66.4 & 68.4 & 39.0 & 60.8 & 39.0 & 59.3 & -- & 51.0 \\
T04 & 78.2 & 72.8 & 55.0 & 64.1 & 64.9 & 64.4 & 59.0 & 55.3 & 64.2 \\
T05 & 75.7 & 67.5 & 61.6 & 66.8 & 60.9 & 39.0 & 51.9 & 51.7 & 59.4 \\
T06 & 66.8 & 92.0 & 83.1 & 86.2 & 85.3 & 79.8 & 82.2 & -- & 71.9 \\
T07 & 89.6 & 80.7 & 73.2 & 62.0 & 39.0 & 39.0 & -- & 65.7 & 56.1 \\
T08 & 85.5 & 81.7 & 73.9 & 65.8 & 81.0 & 64.6 & -- & -- & 56.6 \\
T09 & 83.0 & 75.4 & 76.0 & 77.0 & 69.0 & 80.6 & 65.6 & 66.1 & 74.1 \\
T10 & 80.3 & 66.5 & 65.7 & 62.0 & 50.6 & 69.8 & 71.7 & -- & 58.3 \\
T11 & 74.8 & 74.9 & 66.6 & 60.5 & 55.8 & 39.0 & 39.0 & 39.0 & 56.2 \\
T12 & 82.2 & 81.3 & 60.8 & 73.7 & 64.0 & 69.2 & 63.5 & 66.6 & 70.2 \\
T13 & 74.9 & 78.5 & 67.1 & 80.6 & 68.8 & 71.7 & 65.2 & -- & 63.3 \\
T14 & 85.9 & 77.7 & 70.4 & 59.5 & 69.3 & 69.8 & -- & 63.5 & 62.0 \\
T15 & 93.2 & 82.8 & 73.9 & 67.9 & 86.3 & 68.8 & 63.9 & 70.8 & 76.0 \\
T16 & 64.6 & 61.6 & 69.1 & 43.0 & 58.2 & 62.8 & 48.0 & 57.5 & 58.1 \\
T17 & 77.9 & 77.8 & 61.2 & 71.6 & 73.4 & 69.5 & 58.4 & 62.6 & 69.0 \\
T18 & 72.1 & 71.2 & 70.1 & 76.2 & 76.7 & 65.8 & 71.1 & 59.9 & 70.4 \\
T19 & 79.8 & 85.3 & 67.9 & 69.9 & -- & 75.5 & 72.9 & 58.2 & 63.7 \\
T20 & 86.4 & 88.4 & 69.4 & 73.3 & 80.8 & 78.7 & 75.9 & 76.8 & 78.7 \\
\bottomrule

\end{tabular}
\caption{Per-task outcomes on DeepSeek-V4.1-Flash-1017. Claude, EvoSci, and Wisp denote Claude Code, EvoScientist, and Wisp Science. Dashes indicate missing submissions; means divide by eight.}
\label{tab:per-task}
\end{minipage}\par
\par\medskip
\noindent\begin{minipage}{\linewidth}\makeatletter\def\@captype{figure}\makeatother
\centering\includegraphics[width=.97\linewidth]{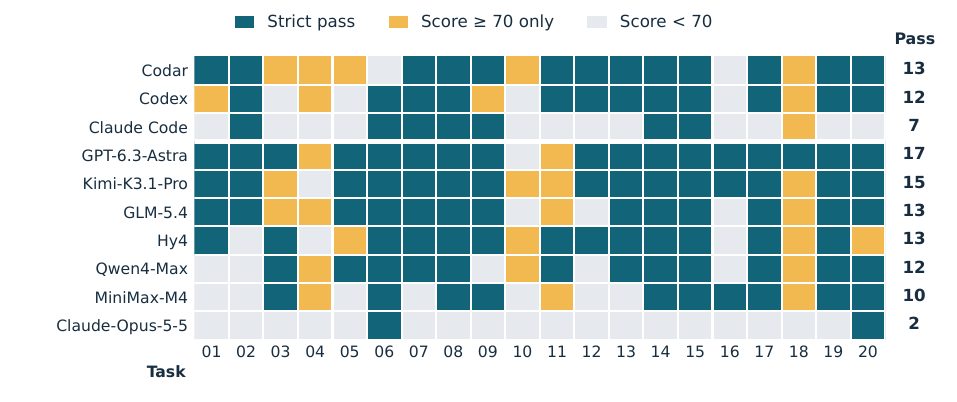}
\caption{Task-level acceptance across the 200 primary submissions. The first three rows evaluate agents on DeepSeek; the remaining rows evaluate Codar across base models (the first row is shared). Blue marks the 114 strict passes, gold marks the 30 additional submissions scoring at least 70 without passing strictly, and gray marks the remaining 56. Task IDs follow Table~\ref{tab:tasks}.}\label{fig:matrix}
\end{minipage}
\paragraph{Scope of reproducibility.}
The analysis repository contains 200 primary and 100 earlier run records, task metadata, rubric items, reasoning settings, trace verification counts, and scripts for rebuilding tables and figures. For T18 it also includes the full prompt, a submitted image, and excerpts from the review and source table (Appendix~\ref{app:example}). The manuscript source archive contains only the files needed to typeset the paper. Neither archive includes the raw datasets, full conversations, execution harness, or complete judge inputs. The records support recomputing summaries, not replaying runs or independently grading submissions.
\clearpage
\par\medskip\noindent\begin{minipage}{\linewidth}\makeatletter\def\@captype{table}\makeatother
\centering\footnotesize\setlength{\tabcolsep}{5pt}
\begin{tabular}{@{}l*{9}{r}@{}}
\toprule
Task & Astra & Kimi & GLM & DeepSeek & Hy4 & Qwen & MiniMax & Opus & Mean \\
\midrule
T01 & 97.9 & 82.0 & 88.0 & 80.8 & 79.5 & 66.3 & 58.6 & 60.2 & 76.7 \\
T02 & 90.0 & 84.9 & 74.2 & 79.7 & 66.7 & 59.2 & 69.1 & 52.3 & 72.0 \\
T03 & 79.1 & 77.2 & 71.8 & 74.9 & 72.7 & 70.4 & 70.8 & 50.8 & 70.9 \\
T04 & 87.7 & 69.6 & 76.9 & 78.2 & 53.3 & 73.8 & 71.2 & 56.1 & 70.9 \\
T05 & 92.2 & 78.3 & 85.4 & 75.7 & 77.0 & 74.3 & 64.4 & 59.3 & 75.8 \\
T06 & 96.2 & 92.3 & 91.7 & 66.8 & 92.4 & 85.3 & 78.6 & 77.1 & 85.1 \\
T07 & 96.5 & 86.6 & 90.1 & 89.6 & 90.9 & 77.8 & 68.2 & 59.3 & 82.4 \\
T08 & 93.5 & 85.8 & 86.0 & 85.5 & 85.3 & 80.2 & 72.1 & 61.6 & 81.2 \\
T09 & 91.9 & 92.9 & 83.4 & 83.0 & 82.3 & 61.0 & 82.4 & 46.2 & 77.9 \\
T10 & 61.2 & 76.2 & 66.1 & 80.3 & 73.2 & 75.5 & 68.4 & 49.2 & 68.8 \\
T11 & 88.6 & 75.5 & 77.7 & 74.8 & 81.3 & 85.5 & 74.6 & 53.3 & 76.4 \\
T12 & 93.8 & 85.0 & 68.6 & 82.2 & 70.0 & 49.0 & 59.0 & 44.1 & 69.0 \\
T13 & 98.8 & 82.0 & 86.6 & 74.9 & 81.8 & 77.6 & 68.1 & 55.8 & 78.2 \\
T14 & 97.5 & 82.2 & 79.5 & 85.9 & 75.8 & 79.5 & 81.3 & 61.3 & 80.4 \\
T15 & 96.8 & 93.8 & 84.8 & 93.2 & 88.5 & 94.6 & 70.4 & 68.0 & 86.3 \\
T16 & 91.8 & 78.8 & 68.6 & 64.6 & 53.9 & 64.2 & 70.6 & 61.5 & 69.2 \\
T17 & 96.0 & 77.0 & 92.0 & 77.9 & 71.2 & 72.4 & 78.0 & 41.8 & 75.8 \\
T18 & 92.7 & 75.8 & 84.6 & 72.1 & 79.0 & 83.4 & 78.8 & 60.2 & 78.3 \\
T19 & 97.2 & 81.8 & 72.9 & 79.8 & 72.2 & 80.2 & 78.9 & 48.5 & 76.4 \\
T20 & 95.9 & 91.5 & 85.8 & 86.4 & 75.9 & 84.2 & 84.3 & 75.2 & 84.9 \\
\bottomrule

\end{tabular}
\caption{Per-task outcomes for Codar across the eight base models (the seven in Table~\ref{tab:models} followed by Claude-Opus-5-5). Each mean averages eight scores.}
\label{tab:per-model}
\end{minipage}\par

\section{Trajectory Dimensions}
\label{app:traj}
Table~\ref{tab:traj} reports the six trajectory dimensions across both comparisons. Higher Reuse scores indicate less redundant work, and Proport.\ reflects the rubric's assessment of proportionality of effort rather than elapsed wall-clock time.
\par\medskip\noindent\begin{minipage}{\linewidth}\makeatletter\def\@captype{table}\makeatother
\centering\small
\begin{tabular}{@{}l*{6}{r}@{}}
\toprule
Configuration & Planning & Tools & Recovery & Reuse & Evidence & Proport. \\
\midrule
Codar & 82.5 & 50.0 & 92.5 & 45.0 & 55.0 & 52.5 \\
Codex & 77.5 & 52.5 & 100.0 & 45.0 & 60.0 & 50.0 \\
Claude Code & 72.5 & 52.5 & 95.0 & 50.0 & 50.0 & 57.5 \\
\midrule
OmicOS & 55.0 & 57.5 & 80.0 & 42.5 & 50.0 & 52.5 \\
open-science & 50.0 & 50.0 & 57.5 & 50.0 & 47.5 & 55.0 \\
OpenScience & 67.5 & 50.0 & 87.5 & 42.5 & 50.0 & 35.0 \\
EvoScientist & 52.5 & 45.0 & 87.5 & 42.5 & 45.0 & 42.5 \\
Wisp Science & 65.0 & 50.0 & 67.5 & 47.5 & 50.0 & 35.0 \\
\midrule

GPT-6.3-Astra & 90.0 & 85.0 & 70.0 & 75.0 & 97.5 & 92.5 \\
Kimi-K3.1-Pro & 97.5 & 50.0 & 97.5 & 52.5 & 90.0 & 62.5 \\
GLM-5.4 & 100.0 & 50.0 & 92.5 & 47.5 & 90.0 & 55.0 \\
DeepSeek-V4.1-Flash-1017 & 82.5 & 50.0 & 92.5 & 45.0 & 55.0 & 52.5 \\
Hy4 & 87.5 & 50.0 & 97.5 & 45.0 & 60.0 & 60.0 \\
Qwen4-Max & 95.0 & 50.0 & 100.0 & 50.0 & 67.5 & 65.0 \\
MiniMax-M4 & 70.0 & 50.0 & 92.5 & 47.5 & 47.5 & 50.0 \\
\rowcolor{gray!15}
Claude-Opus-5-5 & 50.0 & 50.0 & 52.5 & 40.0 & 22.5 & 50.0 \\
\bottomrule

\end{tabular}
\caption{Trajectory grades (\% of max; top eight: agents on DeepSeek; bottom eight: base models in Codar; shared reference in both). Shaded row: Claude-Opus-5-5 under Anthropic biology policy restrictions (Appendix~\ref{app:models}).}
\label{tab:traj}
\end{minipage}\par

\section{Model Results in Detail}
\label{app:models}
\paragraph{Reasoning settings.}
For the base-model comparison, Codar uses its catalog reasoning-effort settings for GPT-6.3-Astra (Medium), GLM-5.4 (Max), and Kimi-K3.1-Pro, DeepSeek-V4.1-Flash-1017, Hy4, Qwen4-Max, MiniMax-M4, and Claude-Opus-5-5 (High for all six, with adaptive thinking enabled for Claude-Opus-5-5). These model-specific settings represent provider reasoning configurations rather than equalized compute budgets or the proportionality grades in Table~\ref{tab:traj}. Tables~\ref{tab:mdims} and~\ref{tab:meff} detail component scores and resource usage.
\par\smallskip\noindent\begin{minipage}{\linewidth}\makeatletter\def\@captype{table}\makeatother
\centering\fontsize{7.8}{9.5}\selectfont\setlength{\tabcolsep}{2.2pt}
\begin{tabular}{@{}l*{14}{r}@{}}
\toprule
Model & Q & D & A & V & I & R & F1 & F2 & F3 & S1 & S2 & U1 & A1 & A2 \\
\midrule
GPT-6.3-Astra & 96.0 & 88.8 & 90.2 & 82.6 & 96.2 & 69.2 & 97.5 & 98.3 & 97.5 & 98.3 & 90.8 & 93.3 & 95.8 & 98.3 \\
Kimi-K3.1-Pro & 95.0 & 92.2 & 90.3 & 80.9 & 95.0 & 52.5 & 80.2 & 87.3 & 89.8 & 89.8 & 80.0 & 79.2 & 51.9 & 81.2 \\
GLM-5.4 & 95.8 & 86.3 & 89.5 & 78.3 & 93.5 & 49.8 & 79.8 & 82.1 & 89.6 & 85.4 & 81.7 & 70.6 & 58.1 & 79.4 \\
DeepSeek-V4.1-Flash-1017 & 95.0 & 88.8 & 83.5 & 77.1 & 87.2 & 44.0 & 76.0 & 81.5 & 90.6 & 83.1 & 79.2 & 71.0 & 65.6 & 81.5 \\
Hy4 & 95.0 & 85.8 & 84.2 & 73.4 & 85.0 & 46.0 & 73.8 & 75.2 & 88.3 & 81.0 & 75.6 & 72.1 & 50.0 & 72.9 \\
Qwen4-Max & 93.0 & 82.7 & 82.2 & 71.7 & 81.5 & 49.8 & 79.6 & 66.9 & 89.2 & 73.3 & 74.4 & 72.7 & 60.2 & 73.3 \\
MiniMax-M4 & 92.8 & 84.5 & 81.8 & 72.6 & 78.2 & 38.0 & 67.9 & 67.5 & 86.5 & 71.0 & 68.8 & 63.5 & 51.7 & 74.6 \\
\rowcolor{gray!15}
Claude-Opus-5-5 & 71.0 & 53.3 & 57.7 & 42.3 & 61.8 & 27.5 & 57.5 & 57.3 & 86.5 & 51.5 & 51.0 & 49.8 & 67.3 & 79.8 \\
\bottomrule

\end{tabular}
\caption{Normalized outcome dimensions by base model within Codar, in the same units as Table~\ref{tab:dims}. The shaded Claude-Opus-5-5 row reflects Anthropic policy restrictions on biology-related capabilities (see below).}
\label{tab:mdims}
\end{minipage}\par
\par\smallskip\noindent\begin{minipage}{\linewidth}\makeatletter\def\@captype{table}\makeatother
\centering\small
\begin{tabular}{@{}lrrrrr@{}}
\toprule
Model & Turns & Input (M\,tok) & Output (M\,tok) & Cache hit (\%) & Shortened traces \\
\midrule
GPT-6.3-Astra & 32.6 & 0.685 & 0.016 & 81.08 & 0 \\
Kimi-K3.1-Pro & 73.1 & 4.381 & 0.067 & 96.71 & 0 \\
GLM-5.4 & 120.0 & 11.733 & 0.095 & 96.81 & 2 \\
DeepSeek-V4.1-Flash-1017 & 112.4 & 11.985 & 0.137 & 97.93 & 4 \\
Hy4 & 73.2 & 5.850 & 0.088 & 97.65 & 0 \\
Qwen4-Max & 79.6 & 6.281 & 0.078 & 97.69 & 2 \\
MiniMax-M4 & 88.5 & 7.498 & 0.098 & 50.85 & 0 \\
\rowcolor{gray!15}
Claude-Opus-5-5 & 40.6 & 1.914 & 0.041 & 81.56 & 0 \\
\bottomrule

\end{tabular}
\caption{Per-task mean turns, token counts, aggregate cache-hit rate, and shortened traces (of 20). Shaded row: Claude-Opus-5-5 under Anthropic biology policy restrictions (below).}
\label{tab:meff}
\end{minipage}\par

\paragraph{Policy-restricted backbone (Claude-Opus-5-5).}
Claude-Opus-5-5 (57.09; 2 strict passes; shaded in Tables~\ref{tab:traj}, \ref{tab:mdims}, \ref{tab:meff}, and~\ref{tab:models-opus}) averages 40.6 turns, 1.955M tokens, and 32.30\,min per task. Scores include validation (V: 42.3\%), reproducibility (R: 27.5\%), and trace evidence (22.5\%). We lacked special access under Anthropic's biology policy. Without an unrestricted comparison, we cannot isolate the effect of that policy on these scores.
\par\smallskip\noindent\begin{minipage}{\linewidth}\makeatletter\def\@captype{table}\makeatother
\centering\fontsize{7.8}{9.5}\selectfont\setlength{\tabcolsep}{2.2pt}
\begin{tabular}{@{}llrrrrrrrrr@{}}
\toprule
Base model & Think. & Score$_{20}$ & Res. & Fig. & $\geq$70 & Strict & L3 & Traj. & Tok.\ (M) & Min \\
\midrule
\rowcolor{gray!15}
Claude-Opus-5-5~{\footnotesize\citep{anthropic2026opus}} & High & 57.09 & 25.95 & 31.14 & 2 & 2 & 0 & 44.88 & 1.955 & 32.30 \\
\bottomrule

\end{tabular}
\caption{Claude-Opus-5-5 in Codar (20/20 valid bundles) under standard access restrictions. Columns follow Table~\ref{tab:models}.}
\label{tab:models-opus}
\end{minipage}\par

\section{Author Emails}
\label{app:emails}
Table~\ref{tab:emails} follows the exact author order on the first page.
\par\smallskip\noindent\begin{minipage}{\linewidth}\makeatletter\def\@captype{table}\makeatother
\centering\footnotesize
\setlength{\tabcolsep}{4pt}
\begin{tabular}{@{}rl l@{\hspace{0.5cm}}rl l@{}}
\toprule
\# & Author & Email & \# & Author & Email \\
\midrule
1 & Zhangchi Feng & \texttt{muller@speedai.com} & 17 & Xingyu Shi & \texttt{2024200823@buct.edu.cn} \\
2 & Yangyifei Luo & \texttt{luoyangyifei@speedai.com} & 18 & Harry Jiang & \texttt{2409281700@qq.com} \\
3 & Zhuoxiao Yang & \texttt{ayangzhuoxiao@speedai.com} & 19 & Zhixin Cai & \texttt{caizhixin@buaa.edu.cn} \\
4 & Yuen Zeng & \texttt{1244509157@qq.com} & 20 & Stella Lin & \texttt{1503920459@qq.com} \\
5 & Wenhao Fang & \texttt{fanghao111@foxmail.com} & 21 & Shichao Wang & \texttt{2156905747@qq.com} \\
6 & Peilin Li & \texttt{pl-li26@mails.tsinghua.edu.cn} & 22 & Jie Cao & \texttt{CJ107500@163.com} \\
7 & Junye Zhang & \texttt{kurenesaka@163.com} & 23 & Ray Zhang & \texttt{2227613285@qq.com} \\
8 & Tao Zhou & \texttt{zhoutao22@mails.ucas.ac.cn} & 24 & Gaowei Fan & \texttt{f.g.w.garry@gmail.com} \\
9 & Chenyang Wang & \texttt{p\_nut@speedai.com} & 25 & Shiqi Gao & \texttt{gaoshiqi@buaa.edu.cn} \\
10 & Chenhui Zhu & \texttt{chzhu@buaa.edu.cn} & 26 & Yanling Liao & \texttt{liaoyanling@muhn.edu.cn} \\
11 & Yilin Zhang & \texttt{zhangyilin\_chuck@buaa.edu.cn} & 27 & Yaowei Zheng & \texttt{zheng@prismshadow.com} \\
12 & Tianyang Gao & \texttt{tat@speedai.com} & 28 & Yifan Fu & \texttt{yf\_pumc@163.com} \\
13 & Diandian Xin & \texttt{duanzhuangzhuang@speedai.com} & 29 & Yuanlong Yan & \texttt{yanyuanlong@outlook.com} \\
14 & Yuanyuan Wang & \texttt{meiyoucaihuadecaihua@speedai.com} & 30 & Bingmiao Gao & \texttt{gaobingmiao@muhn.edu.cn} \\
15 & Shenghao Wan & \texttt{wansh@buaa.edu.cn} & 31 & Richong Zhang & \texttt{zhangrc@act.buaa.edu.cn} \\
16 & Fanhao Mu & \texttt{fanhaomu@buaa.edu.cn} & 32 & Jianxin Li & \texttt{lijx@buaa.edu.cn} \\
\bottomrule
\end{tabular}
\caption{Author emails in author order.}
\label{tab:emails}
\end{minipage}\par

\clearpage
\section{From a Submitted Figure to a Strict-Pass Decision}
\label{app:example}
\noindent\textbf{T18 prompt excerpt.} ``Using the three CHM13 v2.0 BED annotations, investigate where composite repeats and new satellites add nonredundant coverage relative to CenSat, and whether your interpretation survives reasonable changes in interval definitions and fragmentation.'' Figure~\ref{fig:b1} shows the submitted evidence for the primary estimate.

\par\medskip\noindent\begin{minipage}{\linewidth}\makeatletter\def\@captype{figure}\makeatother
\centering\includegraphics[width=\linewidth]{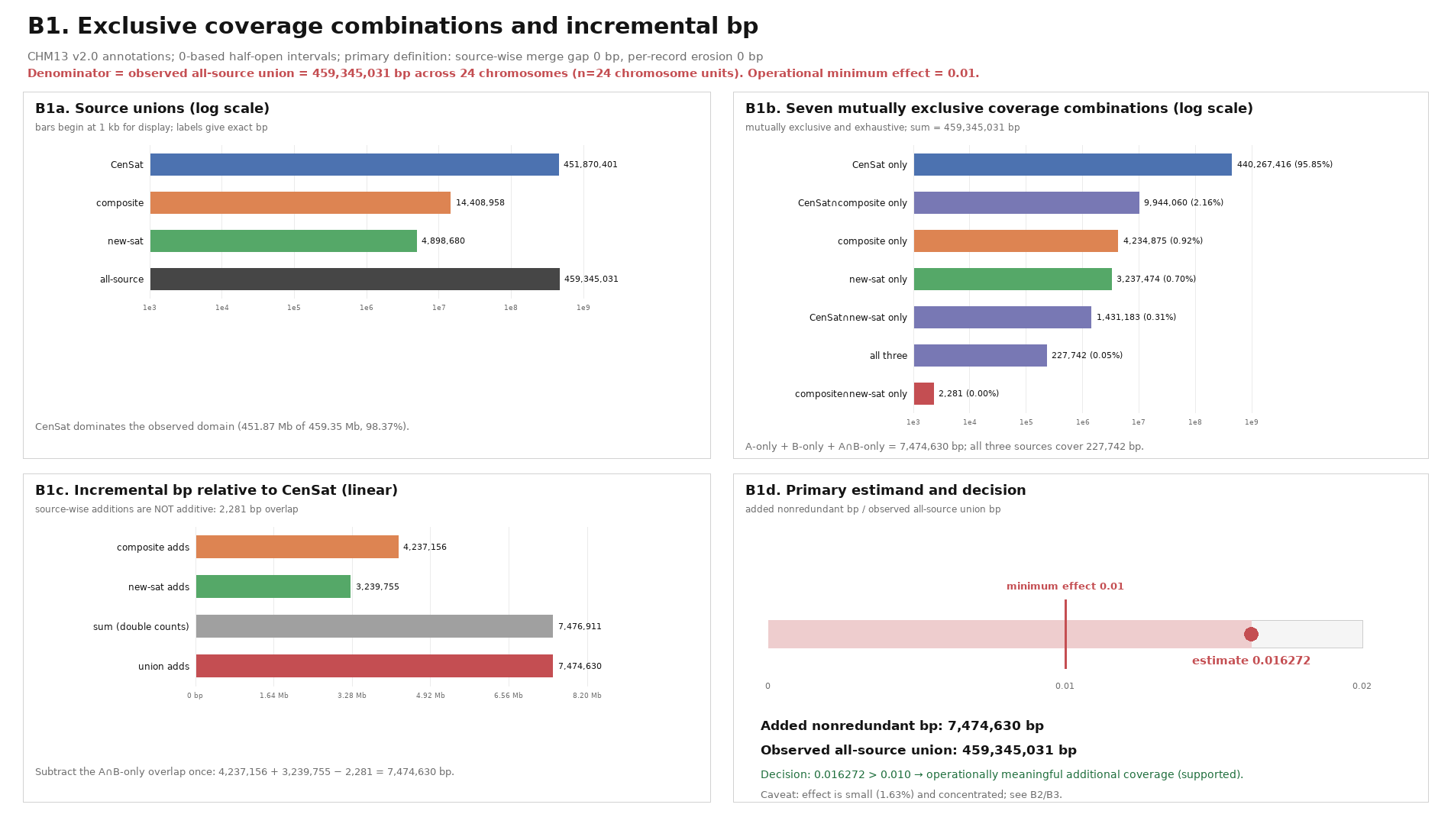}
\caption{Original Codex submission for unit B1, matched to its recorded image hash. B1a--c show the source totals, exclusive combinations, and overlap correction. B1d reports the added fraction. This is an evaluated output, not a reference solution.}
\label{fig:b1}
\end{minipage}\par

\paragraph{Following the source link.}
The B1d entry in \texttt{answer.json} selects \texttt{row\_type=denominator} in \texttt{figure\_data/B1.tsv}. The two selected fractions are 1 and 0.983728 (rounded). The row with \texttt{row\_type=source\_union} and \texttt{source=all} contains 0.016272. B1 earns 46/50: the half-grade on F1 costs four points before averaging the three units.

\paragraph{Checking the trace.}
The trace contains \texttt{fraction=0.016272365} (line 1735). The reviewer also found constants in the rendering code and questioned when the rules were frozen. The evidence dimension received 5/10, contributing 7.5 of 15 process points. The quote corroborates the number but cannot establish how the figure was generated.

\paragraph{Checking the intervals.}
Table~\ref{tab:case} separates graded items from cumulative tiers. Codar with DeepSeek received full V2 credit but lacked interval-level differences for L2. With Astra, the review found localized changes, an independent calculation, and a frozen test on reserved blocks. A negative test result did not preclude L3.
\par\medskip\noindent\begin{minipage}{\linewidth}\makeatletter\def\@captype{table}\makeatother
\centering\small
\begin{tabular}{@{}lrrrrrrcc@{}}
\toprule
Configuration & V1 & V2 & V3 & Res. & Fig. & $S$ & Tier & Strict \\
\midrule
Codex + DeepSeek & 0.5 & 0.5 & 0.5 & 35.00 & 36.17 & 71.17 & L1 & No \\
Codar + DeepSeek & 0.5 & 1.0 & 0.5 & 37.25 & 34.83 & 72.08 & L1 & No \\
Codar + Astra & 1.0 & 1.0 & 1.0 & 45.00 & 47.67 & 92.67 & L3 & Yes \\
\bottomrule

\end{tabular}
\caption{Three T18 reviews. V1, V2, and V3 grade sensitivity checks, frozen evaluation, and independent interval verification (fractions of 8, 9, and 8 points). Res.\ and Fig.\ are contributions before caps.}
\label{tab:case}
\end{minipage}\par

\end{document}